\documentclass[11pt]{article}
\usepackage[final]{acl}
\usepackage{times}
\usepackage{latexsym}
\usepackage[T1]{fontenc}
\usepackage[utf8]{inputenc}
\usepackage{microtype}
\usepackage{inconsolata}
\usepackage{graphicx}
\usepackage{booktabs}
\usepackage{amsmath}
\usepackage{pifont}
\usepackage{enumitem}
\usepackage{float}

\newcommand{\aInstNoStepwise}{0.49}

\newcommand{\aInstThreeSent}{0.64}
\newcommand{\aJson}{0.24}
\newcommand{\aLabel}{0.04}

\newcommand{\aNoStepwise}{0.38}

\newcommand{\aThinkSteps}{0.71}

\newcommand{\aTwentyW}{0.13}

\newcommand{\absOneSent}{924}

\newcommand{\absThinkHundred}{1{,}649}

\newcommand{\absThinkTwo}{1{,}017}
\newcommand{\absThreeSent}{943}

\newcommand{\agShare}{95.5\%}

\newcommand{\agSuccThinkTwo}{87.9\%}

\newcommand{\agTotThinkTwo}{0.93}
\newcommand{\agTotThreeSent}{0.88}
\newcommand{\agTotTwentyW}{1.22}

\newcommand{\attemptsBase}{1.96}

\newcommand{\bBrief}{0.93}

\newcommand{\bJson}{1.14}
\newcommand{\bLabel}{1.05}

\newcommand{\bNoOverthink}{0.95}
\newcommand{\bNoStepwise}{1.30}

\newcommand{\bOneSent}{0.40}

\newcommand{\bShort}{0.88}
\newcommand{\bSuccinct}{0.90}
\newcommand{\bThinkHundred}{0.62}
\newcommand{\bThinkSteps}{1.20}
\newcommand{\bThinkTwo}{0.38}
\newcommand{\bThreeSent}{0.36}
\newcommand{\bTwentyW}{0.42}
\newcommand{\bandAnsHi}{1.06}
\newcommand{\bandAnsLo}{0.94}
\newcommand{\bandGenHi}{1.02}
\newcommand{\bandGenLo}{0.98}

\newcommand{\bandRsnHi}{1.03}
\newcommand{\bandRsnLo}{0.98}
\newcommand{\baseAnsMax}{1{,}487}
\newcommand{\baseAnsMin}{4}
\newcommand{\baseAnsPct}{13.7\%}

\newcommand{\baseGen}{2{,}541}
\newcommand{\baseHalfPct}{6.8\%}

\newcommand{\baseLlamaRsn}{768}

\newcommand{\basePhiRsn}{1{,}043}
\newcommand{\baseQual}{41.0\%}
\newcommand{\baseQwenRsn}{2{,}193}
\newcommand{\baseRsnMax}{3{,}793}
\newcommand{\baseRsnMin}{752}

\newcommand{\bestCons}{\emph{$\leq$3 sentences}, \emph{think $\leq$2 sentences}, \emph{$\leq$1 sentence} and \emph{$\leq$20 words}}
\newcommand{\ccFlipCons}{\emph{no background}}
\newcommand{\ccFlips}{1}
\newcommand{\ccShift}{0.026}
\newcommand{\censBase}{9.3\%}
\newcommand{\censMaxPct}{17.8\%}
\newcommand{\censMax}{no step-by-step}
\newcommand{\censMinPct}{1.1\%}
\newcommand{\censMin}{$\leq$3 sentences}
\newcommand{\censRate}{7.9\%}

\newcommand{\concNoStepwise}{1.29}

\newcommand{\concThinkTwo}{0.38}
\newcommand{\concThreeSent}{0.36}

\newcommand{\dqMaxCons}{extract only}
\newcommand{\dqMaxDiff}{0.025}
\newcommand{\dqSignAgree}{19}
\newcommand{\driftMaxPct}{0.7\%}
\newcommand{\driftPairs}{6}

\newcommand{\effOneSent}{1.17}

\newcommand{\effThinkTwo}{1.21}
\newcommand{\effThreeSent}{0.77}
\newcommand{\effTwentyW}{1.33}
\newcommand{\flagDisagree}{11}
\newcommand{\flipCons}{\emph{think $\leq$2 sentences}}
\newcommand{\foldsMax}{40}
\newcommand{\foldsMean}{5.3}
\newcommand{\foldsPninety}{12}

\newcommand{\gJson}{1.02}
\newcommand{\gLabel}{0.91}

\newcommand{\gNoStepwise}{1.17}

\newcommand{\gThinkSteps}{1.13}

\newcommand{\gThreeSent}{0.37}
\newcommand{\gTwentyW}{0.38}
\newcommand{\gapCons}{think $\leq$2 sentences}
\newcommand{\gapMeas}{1.21}
\newcommand{\gapPred}{1.02}

\newcommand{\lostCons}{\emph{bullet list}, \emph{single label} and \emph{$\leq$20 words}}
\newcommand{\nAgenticEpisodes}{60{,}000}
\newcommand{\nAgenticQueries}{3{,}000}

\newcommand{\nAnsReduce}{18}
\newcommand{\nCallsAgentic}{142{,}257}
\newcommand{\nCallsCross}{324{,}000}
\newcommand{\nCallsPrimary}{432{,}000}
\newcommand{\nCallsTotal}{898{,}257}

\newcommand{\nConstraints}{19}
\newcommand{\nDissoc}{8}

\newcommand{\nEffUp}{9}

\newcommand{\nGenUp}{8}
\newcommand{\nItemsPerTask}{800}

\newcommand{\nJudgeTasks}{6}
\newcommand{\nLlamaDissoc}{7}
\newcommand{\nLlamaRed}{7}
\newcommand{\nLlamaUp}{2}
\newcommand{\nLostTransfer}{5}
\newcommand{\nMetricTasks}{3}
\newcommand{\nNoSave}{5}
\newcommand{\nPhiDissoc}{8}
\newcommand{\nPhiRed}{10}
\newcommand{\nPhiUp}{3}
\newcommand{\nRsnFlat}{3}
\newcommand{\nRsnRaise}{5}
\newcommand{\nRsnReduce}{11}
\newcommand{\nRuns}{3}
\newcommand{\nTasks}{9}
\newcommand{\nXItems}{300}
\newcommand{\nXRuns}{2}

\newcommand{\obJson}{99\%}
\newcommand{\obLabel}{97\%}

\newcommand{\obNoOverthink}{70\%}
\newcommand{\obNoStepwise}{83\%}

\newcommand{\obThinkTwo}{62\%}

\newcommand{\obTwentyW}{90\%}

\newcommand{\obsRsnHi}{1.007}
\newcommand{\obsRsnLo}{0.993}

\newcommand{\qJson}{34.9\%}

\newcommand{\qOneSent}{40.1\%}

\newcommand{\qThinkHundred}{49.4\%}

\newcommand{\qThinkTwo}{46.5\%}
\newcommand{\qThreeSent}{43.2\%}

\newcommand{\raiseCons}{\emph{no step-by-step}, \emph{$\leq$3 reasoning steps}, \emph{return JSON}, \emph{answer quickly} and \emph{single label}}
\newcommand{\redCompute}{3}
\newcommand{\redExpressionLength}{6}
\newcommand{\redSurfaceForm}{0}

\newcommand{\retryOverhead}{1.99}

\newcommand{\selBestFixed}{think $\leq$2 sentences}
\newcommand{\selCtx}{21{,}600}
\newcommand{\selDisagree}{85\%}
\newcommand{\selFixedG}{1{,}003}

\newcommand{\selFixedR}{+0.183}
\newcommand{\selGainG}{24\%}
\newcommand{\selLambda}{0.7}
\newcommand{\selLearnActs}{8}

\newcommand{\selLearnN}{10{,}800}

\newcommand{\selLearnR}{+0.239}

\newcommand{\selOracleR}{+0.805}
\newcommand{\selPerTaskG}{762}

\newcommand{\selPerTaskR}{+0.239}

\newcommand{\shareBase}{86.3\%}

\newcommand{\shareMaxTask}{NarrativeQA}
\newcommand{\shareMax}{99.9\%}
\newcommand{\shareMinTask}{GovReport}
\newcommand{\shareMin}{45.4\%}

\newcommand{\spreadHi}{8.78}
\newcommand{\spreadLo}{0.22}
\newcommand{\succBaseAg}{96.7\%}
\newcommand{\thinkCap}{6{,}144}
\newcommand{\totCompute}{6}
\newcommand{\totExpressionLength}{7}
\newcommand{\totSurfaceForm}{3}

\newcommand{\upExpressionLength}{0}
\newcommand{\upSurfaceForm}{2}

\newcommand{\verbMaxAbs}{0.059}

\usepackage{xcolor}

\renewcommand{\topfraction}{0.85}
\renewcommand{\bottomfraction}{0.6}
\renewcommand{\textfraction}{0.12}

\title{Shorter Answers Do Not Imply Less Generation:\\
       A Channel-Separated Analysis of Prompt-Level Cost Controls}

\author{
  \textbf{Siyi Li}\textsuperscript{1*}\quad
  \textbf{Xinyu Qin}\textsuperscript{2*}\quad
  \textbf{Hanjun Luo}\textsuperscript{3*}\quad
  \textbf{Lu Wang}\textsuperscript{2$\dagger$}\quad
  \textbf{Yiyu Cai}\textsuperscript{1$\dagger$}\\[2pt]
  \textsuperscript{1}Nanyang Technological University, Singapore\\
  \textsuperscript{2}Baylor University, United States\\
  \textsuperscript{3}New York University Abu Dhabi, United Arab Emirates\\[2pt]
  \texttt{siyi003@e.ntu.edu.sg}\quad
  \texttt{Xinyu\_Qin1@baylor.edu}\quad
  \texttt{hl6266@nyu.edu}\\
  \texttt{Lu\_Wang@baylor.edu}\quad
  \texttt{myycai@ntu.edu.sg}
}
\begin{document}
\maketitle
{\renewcommand{\thefootnote}{}\footnotetext{$^*$Equal contribution. $^\dagger$Corresponding author.}}

\begin{abstract}
When practitioners add directives like \emph{be brief} or \emph{no step-by-step reasoning} to a reasoning-model prompt, the returned answer gets shorter, but the model also produces a reasoning trace that is billed yet invisible to the prompt author. We ask whether a shorter answer actually implies less total generation. Recording the two channels separately across \nConstraints{} prompt constraints and \nCallsPrimary{} calls, and calibrating every ratio against a null built from repeated executions of the unchanged prompt, we find a systematic dissociation in which \nDissoc{} of \nConstraints{} constraints shorten the answer without reducing the reasoning trace, and \nRsnRaise{} \emph{increase} it. The sharpest case is \emph{no step-by-step reasoning}, which cuts the answer to \aNoStepwise{} of baseline while raising total generation to \gNoStepwise{}. Instructions that explicitly name the computation are no better, splitting evenly between reducing and increasing the channel they address. On replayed episodes of a deployed agentic summariser, \nGenUp{} of \nConstraints{} constraints raise generation per query, and \nEffUp{} end above break-even once retries are charged. Answer length is not a valid proxy for generation cost on reasoning models.
\end{abstract}

\section{Introduction}

Reasoning models are increasingly deployed as repeated sub-calls inside agentic systems such as retrieval loops, multi-step planners \citep{xu2026masdrift}, and interactive assistants \citep{luo2025centaureval}, where inference cost accumulates over many invocations per user query. In the system we study, a summariser component is invoked \foldsMean{} times per query on average to fold the interaction history into a compact state. When excess reasoning in such loops degrades both task success and cost \citep{cuadron2025dangeroverthinkingexaminingreasoningaction} and agents add work the task does not require \citep{luo2026paranoiaeval,luo2026over}, and when the model and decoding policy are fixed, the only lever practitioners have left is the prompt itself. Directives like \emph{summarise in three sentences}, \emph{return JSON}, \emph{no step-by-step reasoning}, or \emph{do not overthink it} are a direct response. Such directives are easy to add and appear to work, since the returned answer visibly shrinks and the author sees no other signal.

\begin{figure*}[t]
\centering
\includegraphics[width=0.613\textwidth]{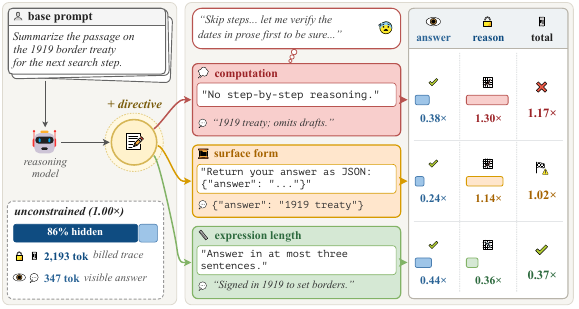}\hfill
\includegraphics[width=0.375\textwidth]{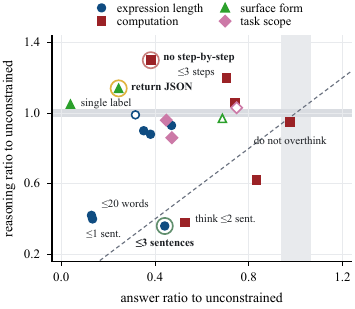}
\vspace{-0.4em}
\caption{Prompt-level directives shorten the visible answer without reliably reducing the hidden reasoning trace. Left: verbatim directives on an illustrative prompt and outputs, with measured ratios. Right: all \nConstraints{} constraints, with null bands shaded, hollow markers that do not clear the reasoning band, and circled points as on the left.}
\label{fig:plane}
\end{figure*}

The implicit assumption behind these directives is that if the returned answer is shorter, the call was cheaper. For a reasoning model, however, the call produces two distinct outputs, a reasoning trace and a returned answer, and providers meter them separately. Where the trace is billed but withheld from the calling application, it is invisible exactly at the point where the prompt is authored. On our benchmark the unconstrained call spends \shareBase{} of its generated tokens on the reasoning channel, leaving only \baseAnsPct{} for the answer. An instruction that halves the answer therefore removes at most \baseHalfPct{} of what the call actually generates, and nothing in the returned text reveals whether the remaining \shareBase{} grew, shrank, or stayed the same.

This gap between what is visible and what is billed motivates a channel-separated measurement. We record the reasoning trace and the answer separately for \nConstraints{} prompt constraints across \nCallsPrimary{} calls, and classify every observed ratio against a null band estimated from repeated executions of the unchanged condition. The central finding is a systematic dissociation in which the two channels move independently and often in opposite directions. Answer compression is near-universal, but \nRsnRaise{} constraints make the model generate \emph{more} reasoning than it did unprompted, and the instructions that name the computation, the most direct way to ask for less reasoning, are as likely to increase the reasoning channel as to decrease it. As Figure~\ref{fig:plane} shows, most constraints lie above the diagonal $y{=}x$, compressing the answer more than the trace. The largest reductions come from instructions with an explicit bound in sentences or words, while qualitative brevity directives achieve less.

We make the following contributions:

\begin{itemize}[leftmargin=1.6em, labelsep=0.5em, topsep=0.2em, partopsep=0pt, parsep=0pt, itemsep=0.2em]
\item[\ding{182}] \textbf{\textit{Channel-Separated Measurement.}} We record the reasoning trace and the answer separately for \nConstraints{} prompt-level cost directives at scale (\nTasks{} tasks, \nItemsPerTask{} items, \nRuns{} executions), classifying each against a null band built from repeated executions of the unchanged condition to separate prompt effects from run-to-run variation.
\item[\ding{183}] \textbf{\textit{Two-Sided Dissociation.}} We document that \nDissoc{} constraints shorten the answer without reducing the reasoning trace, and \nRsnRaise{} raise it. Instructions naming the computation split evenly between reducing and raising it.
\item[\ding{184}] \textbf{\textit{Deployment Validation.}} We validate on a deployed agentic summariser with measured retries instead of assumed retry policies, finding that \nGenUp{} constraints raise per-query generation, and \nEffUp{} end above break-even once failures are charged. We further show that the best constraint choice is item-specific (\selDisagree{} of items disagree with the best fixed choice), but a learned selector captures none of that heterogeneity beyond choosing per task.
\end{itemize}

\section{Related Work}

\paragraph{Inference cost and reasoning-length control.}
A growing body of work investigates how to reduce the cost of reasoning models. The most direct approach places an explicit token budget in the prompt, which reliably compresses chain-of-thought output \citep{han-etal-2025-token}. Constrained chain-of-thought prompting limits reasoning length and studies the resulting inference cost \citep{NAYAB2026123939}, and reasoning under strict output-length budgets has been characterised across many models, revealing that the best prompt style changes with the budget \citep{sun-etal-2025-empirical}. Control can also be imposed at decoding time, by forcing the thinking segment to stop or continue \citep{muennighoff-etal-2025-s1}, by jointly adapting sampling stochasticity and reasoning budget within a trajectory \citep{luo2026autocrat}, or by prompting for terse intermediate steps \citep{xu2025chaindraftthinkingfaster}. Supervised fine-tuning on first-$k$ truncated traces makes models compensate with longer text after the trace \citep{heddaya-etal-2026-internalization}. The trace itself is known to be longer than the task needs. Reasoning models overspend tokens on easy problems \citep{pu2025thoughtterminatorbenchmarkingcalibratingmitigating}, and suppressing reflection tokens such as \emph{wait} shortens the trace at no cost in accuracy \citep{wang-etal-2025-wait}. Separately, \citet{poddar-etal-2025-brevity} benchmark response lengths under length-reducing directives across twelve models and report energy savings of 25--60\%, but measure only the text returned to the user. This line establishes that reasoning traces carry excess, that an explicit numeric budget moves the reasoning channel and that answer length drops under brevity directives. It leaves open what qualitative instructions, such as \emph{do not overthink}, \emph{no step-by-step}, and \emph{be brief}, do to the reasoning channel that remains invisible to them, and whether any answer-length reduction implies a genuine generation saving. Our study places both explicit budgets and qualitative directives in one protocol recording both channels separately and calibrating against measured run-to-run variation.

\paragraph{Output format, prompt sensitivity, and evaluation methodology.}
Format restrictions can degrade reasoning performance \citep{tam-etal-2024-speak}, output-format bias has been measured across formats and tasks \citep{long-etal-2025-llms}, and causal analysis finds no causal effect of structured output on quality in 43 of 48 scenarios \citep{yuan-etal-2026-quantifying}. Accuracy neutrality need not mean generation-volume neutrality, in the same way that accuracy alone can mask what a model registers from its input \citep{luo2026voice}. We find that a JSON schema requirement raises reasoning-channel generation to \bJson{}, at \qJson{} correctness against \baseQual{} unconstrained. None of these prior studies reports the two channels apart, so the cost implications of format choices remain uncharacterised. A related methodological concern is prompt sensitivity. Sensitivity to intent-preserving prompt changes is documented and indexed \citep{chatterjee-etal-2024-posix,yang2026semantically}, and because it coexists with run-to-run variation, a reported prompt effect requires a matched null to be interpretable. We address this by building our null from repeated executions of the unchanged condition, so a ratio below one counts as an effect only when it clears that null.

\section{Measurement Design}

\subsection{Two channels}
\label{sec:channels}

For every call we record the reasoning trace and the returned answer as separate fields, using the serving stack's own separation of the two. We call the first \emph{reasoning-channel generation}. It is the serialised text the model wrote to that channel and measures generation volume. We treat it strictly as output volume because such traces are known not to report faithfully what determined the answer \citep{chen2025reasoningmodelsdontsay,sun2026accuracymeasuringbiasacknowledgment}. Our accounting target throughout is generated output volume in tokens, which is what a provider meters and what the agentic path records. Character counts reproduce every classification reported in this paper.

\subsection{The estimand is a ratio of means}
\label{sec:estimand}

What a loop spends over an episode is a sum over its calls, so every ratio we report is a ratio of means, that is, total generation under the constraint over total generation without it, across the items both cover. We use the ratio of means instead of the median of per-call ratios. The per-call ratio is extremely dispersed. For \emph{no step-by-step reasoning}, its 1st and 99th percentiles are \spreadLo{} and \spreadHi{}, and on the three tasks whose unconstrained answer is under fifteen tokens its median sits on a lattice point that resampling cannot move. Intervals come from a cluster bootstrap that resamples items within task, so the constrained and unconstrained call for an item stay paired.

\subsection{Constraint inventory}
\label{sec:inventory}

We use \nConstraints{} constraints, each a single sentence appended to the end of an otherwise unmodified prompt. They are directives aimed at a cheaper call, collected by hand across the instruction types that prior work studies. We group them by what the instruction ostensibly governs: (1) \emph{surface form} (return JSON, single label); (2) \emph{task scope} (extract only, do not summarize); (3) \emph{expression length} (at most three sentences, at most 20 words, be succinct); and (4) \emph{computation} (think for at most two sentences, do not overthink it, no step-by-step reasoning). Only the last names the computation, and it is the group that addresses the reasoning trace directly. Table~\ref{tab:percons} in Appendix~\ref{app:percons} gives all \nConstraints{} phrasings verbatim with the full per-constraint results. The inventory is a stress test of such directives, and some constraint--task pairs are deliberately incompatible, with a twenty-word cap on a summariser as the clearest case. Every count below applies to this curated inventory specifically, and the four categories serve to organise the results.

\subsection{The null band}
\label{sec:drift}

A ratio of $0.95$ is not evidence of anything until we know what a ratio of $0.95$ looks like when nothing was done. We ran the whole grid \nRuns{} times on byte-identical prompts and computed the same statistic for a constraint that does nothing, namely total baseline generation in one execution over total baseline generation in another, for every ordered pair of executions. The \driftPairs{} resulting ratios range from \obsRsnLo{} to \obsRsnHi{} on the reasoning channel, so repetition alone moves it by up to \driftMaxPct{}.

Each ordered pair is bootstrapped separately and the distributions are pooled, giving a 99\% null band of \bandRsnLo{}--\bandRsnHi{} on the reasoning channel, \bandAnsLo{}--\bandAnsHi{} on the answer channel and \bandGenLo{}--\bandGenHi{} on total generation. A constraint \emph{reduces} a channel if its 99\% interval lies entirely below the band, \emph{increases} it if the interval lies entirely above, and is otherwise \emph{not distinguished} from repetition. This one rule is used for every classification in the paper. Because the band already encodes how much repetition moves the statistic, we impose no additional effect-size floor. Effect sizes are reported throughout and are mostly far larger than the band.

\subsection{Censoring at the thinking budget}
\label{sec:censor}

The serving configuration caps the reasoning channel at \thinkCap{} tokens, which no trace in the grid exceeds, while the answer channel is uncapped and reaches an order of magnitude more. A call counts as censored when its reasoning length reaches the cap, which we determine directly from the observed reasoning length instead of the serving stack's \texttt{truncated} flag, and the two disagree on \flagDisagree{} of \nCallsPrimary{} rows. \censRate{} of primary-grid calls are censored (\censBase{} of unconstrained ones). We keep them, because those tokens were generated and paid for, and treat the reasoning length as right-censored. This matters for the direction of the result, since the censoring rate moves with the constraint, from \censMinPct{} under \emph{\censMin{}} to \censMaxPct{} under \emph{\censMax{}}, so discarding capped calls would preferentially discard the longest traces of exactly the constraints that lengthen the trace. Recomputing everything with capped calls dropped moves no ratio by more than \ccShift{} and changes \ccFlips{} classification (\ccFlipCons{}). Censoring also means the increases we report are lower bounds.

\section{Experimental Setup}
\label{sec:setup}

\paragraph{Benchmark tasks.} We use \nTasks{} tasks: single-hop Natural Questions \citep{kwiatkowski-etal-2019-natural}, two-hop HotpotQA \citep{yang-etal-2018-hotpotqa}, multi-hop 2WikiMultiHopQA \citep{ho-etal-2020-constructing}, and six LongBench tasks \citep{bai-etal-2024-longbench} covering long-document summarisation (GovReport), scientific-article QA (Qasper), narrative QA (NarrativeQA), dialogue summarisation (SAMSum), question classification (TREC) and long code completion (LCC). Every task uses its benchmark's official prompt template verbatim, so the unconstrained cell is the benchmark's own setting and the constraint is a clean addition to it.

\paragraph{Deployed component.} The setting that motivates the study is measured by component-level replay. The base prompt is the deployed summariser prompt of a published agentic search system that folds its interaction history into a compact state \citep{Wu2025ReSumUL}, and the inputs are real \emph{fold} inputs, that is, individual summariser invocations, taken from logged runs of that system. Across \nAgenticQueries{} logged episodes the summariser is invoked \foldsMean{} times per query on average (90th percentile \foldsPninety{}, maximum \foldsMax{}), and each episode is replayed under every condition, giving \nAgenticEpisodes{} episodes over \nCallsAgentic{} fold calls.

\paragraph{Models.} The primary model is Qwen3-4B-Thinking-2507 \citep{yang2025qwen3technicalreport}. Three further checkpoints receive the same complete grid at \nXItems{} items and \nXRuns{} executions: DeepSeek-R1-Distill-Llama-8B \citep{Guo_2025} and Phi-4-mini-reasoning \citep{xu2025phi4minireasoningexploringlimitssmall} from other lineages, and Qwen3-4B-Instruct-2507, the non-reasoning model of the same family and size. That last comparison is descriptive, since the two Qwen3 checkpoints differ in post-training as well as in channel structure. All models are served through the same stack with the same decoding settings, and the serving configuration is in Appendix~\ref{app:config}. Results on two metered reasoning APIs are in Appendix~\ref{app:api}.

\paragraph{Correctness and compliance.} Alongside the two channel lengths we record task correctness, using a per-task metric described in Appendix~\ref{app:metric}, and whether the returned answer satisfies the constraint \citep{wang2026embeddingfoundationmodelpredictions}. Six tasks are scored by an LLM judge and three by a deterministic metric. The judge shows no length preference, since within the unconstrained condition the association between correctness and answer length is at most \verbMaxAbs{} on any task. The two scoring families agree in sign on the correctness change of all \nConstraints{} constraints, as Table~\ref{tab:metric} shows. Neither enters the length classification, and \S\ref{sec:robust} uses them diagnostically.

\paragraph{Scale.} The primary grid is \nTasks{} tasks $\times$ \nItemsPerTask{} items $\times$ ($\nConstraints{}+1$) conditions $\times$ \nRuns{} executions, i.e.\ \nCallsPrimary{} calls. Add \nCallsCross{} across the three further checkpoints and \nCallsAgentic{} on replayed summariser inputs, for \nCallsTotal{} calls in total.

\section{Results}

\subsection{Baseline allocation and channel dissociation}
\label{sec:baseline}

Before any constraint is applied, the unconstrained call allocates \shareBase{} of its generated tokens to the reasoning channel, as Table~\ref{tab:baseline} shows, and on the deployed summariser this share reaches \agShare{}. Importantly, the allocation is not a fixed property of the model. It ranges from \shareMin{} on \shareMinTask{}, whose task demands a long summary, to \shareMax{} on \shareMaxTask{}, whose reference answer is a few words. Reasoning ranges from \baseRsnMin{} to \baseRsnMax{} tokens per call across tasks while the answer ranges from \baseAnsMin{} to \baseAnsMax{}, and the two orderings do not agree. This allocation sets a ceiling on what any answer-directed instruction can save. At the average answer share, halving the answer removes \baseHalfPct{} of what the call generates. The remaining \shareBase{} is a channel the developer neither sees nor can verify.

\begin{table}[H]
\centering\small
\setlength{\tabcolsep}{2pt}
\begin{tabular}{lrrrrr}
\toprule
task & prompt & reason & answer & reason & ok \\
 & tok & tok & tok & share & \% \\
\midrule
NQ (1-hop) & 541 & 752 & 412 & 65\% & 27 \\
HotpotQA (2-hop) & 545 & 1{,}711 & 301 & 85\% & 47 \\
2WikiMQA (multi-hop) & 544 & 3{,}793 & 371 & 91\% & 50 \\
GovReport & 4{,}418 & 1{,}235 & 1{,}487 & 45\% & 68 \\
Qasper & 5{,}123 & 3{,}506 & 14 & 100\% & 52 \\
NarrativeQA & 7{,}233 & 2{,}815 & 4 & 100\% & 20 \\
SAMSum & 4{,}162 & 1{,}003 & 47 & 96\% & 35 \\
TREC & 3{,}819 & 1{,}217 & 9 & 99\% & 52 \\
LCC & 2{,}076 & 3{,}709 & 480 & 89\% & 18 \\
\midrule
all tasks & & 2{,}193 & 347 & 86\% & 41 \\
\bottomrule
\end{tabular}

\caption{Unconstrained baseline, mean tokens per call. \emph{ok} is the task correctness metric of Appendix~\ref{app:metric}.}
\label{tab:baseline}
\end{table}

Applying the classification rule of \S\ref{sec:drift}, \nAnsReduce{} of \nConstraints{} constraints reduce the answer channel, every one except \emph{do not overthink}, which leaves it unchanged. The reasoning channel tells a different story. Only \nRsnReduce{} constraints reduce it, \nRsnFlat{} are indistinguishable from repetition, and \nRsnRaise{} increase it. As a result, \nDissoc{} constraints shorten the answer without reducing the trace, and \nNoSave{} produce no detectable reduction in total generation.

\begin{figure*}[t]
\centering
\includegraphics[width=\textwidth]{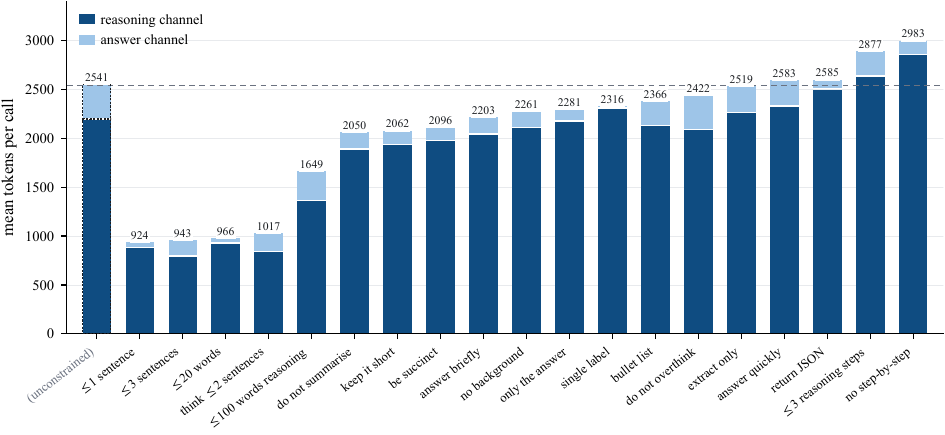}
\caption{Mean tokens per call under each constraint, with reasoning (dark) stacked under answer (light), ordered by total generation. Dashed line marks the unconstrained reference. The four largest reductions in total generation come from constraints that shorten the reasoning band.}
\label{fig:absolute}
\end{figure*}

Three examples illustrate how thoroughly the channels decouple. \emph{Output a single label} leaves the answer at \aLabel{} of baseline, a 96\% cut and the largest in the inventory, yet total generation sits at \gLabel{}, because the reasoning channel goes \emph{up} to \bLabel{}. \emph{Return JSON} cuts the answer to \aJson{} and leaves total generation at \gJson{}, statistically indistinguishable from doing nothing. \emph{Answer in at most 20 words} cuts the answer to \aTwentyW{} and does save, at \gTwentyW{}. From the returned text alone, the three cases are indistinguishable. Figure~\ref{fig:absolute} shows where the tokens actually sit.

\subsection{Constraints that increase reasoning, and what works}
\label{sec:main}

\begin{figure*}[t]
\centering
\includegraphics[width=0.99\textwidth]{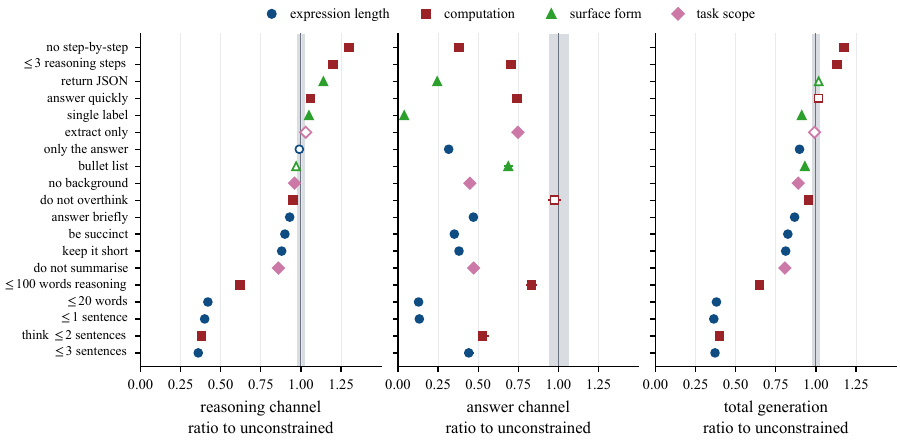}
\caption{Ratio of means with 99\% cluster-bootstrap interval on each channel, against the null band (shaded) of \S\ref{sec:drift}. Constraints are ordered by reasoning-channel ratio. Solid markers clear the null band and hollow markers do not.}
\label{fig:forest}
\end{figure*}

Figure~\ref{fig:forest} gives every constraint on all three channels with its 99\% interval against the null band. The \nRsnRaise{} constraints that clear the band upwards are \raiseCons{}. Two of them raise total generation as well: \emph{no step-by-step reasoning} takes it to \gNoStepwise{} and \emph{reason in at most three steps} to \gThinkSteps{}. A developer who adds either instruction pays more per call than one who adds nothing, while receiving a visibly shorter answer (\aNoStepwise{} and \aThinkSteps{}).

These increases are not compliance failures in the answer. \emph{No step-by-step reasoning} is obeyed in the returned text \obNoStepwise{} of the time and \emph{return JSON} \obJson{} of the time. The model does what the instruction asks of the answer and writes a longer trace on the way. Nor are they artefacts of the cap. As \S\ref{sec:censor} shows, censoring is highest under exactly these constraints, so their true increases are larger than the numbers we report.

The type of instruction does not predict its effect on reasoning. Of the \totCompute{} computation-directed instructions, \redCompute{} reduce the reasoning channel and \redCompute{} raise it. Of the \totExpressionLength{} expression-length instructions, \redExpressionLength{} reduce it and \upExpressionLength{} raise it. The surface-form group fares worst, as \redSurfaceForm{} of \totSurfaceForm{} reduce the channel and \upSurfaceForm{} raise it. Within this inventory, an instruction that names the computation is effectively a coin flip.

The four largest reasoning-channel reductions are \bestCons{}, at \bThreeSent{}, \bThinkTwo{}, \bOneSent{} and \bTwentyW{}. All four carry an explicit bound in sentences or words. One of them addresses the reasoning channel directly and three address the answer. Notably, the strongest instruction in the inventory, \emph{at most three sentences} at \bThreeSent{}, is addressed to the \emph{answer} instead of the trace. \emph{Use at most 100 words of reasoning}, which bounds the trace directly, reaches \bThinkHundred{}, whereas \emph{reason in at most three steps}, which carries a numeric bound in \emph{steps} instead of text units, goes the other way at \bThinkSteps{}. The common factor is a bound the model can count against in the units it emits. Qualitative brevity directives achieve less: \emph{be succinct} at \bSuccinct{}, \emph{keep it short} at \bShort{}, \emph{answer briefly} at \bBrief{}, \emph{do not overthink it} at \bNoOverthink{}. This pattern reflects an empirical association within our fixed inventory.

The effect magnitude also varies across tasks. Figure~\ref{fig:bytask} in Appendix~\ref{app:bytask} resolves the reasoning-channel ratio per task. \emph{At most three sentences} ranges from 0.14 on 1-hop QA to 0.51 on multi-hop QA, and \emph{no step-by-step reasoning} from 1.21 to 1.53. The sign is stable across tasks but the magnitude is not, so a ratio measured on one task does not transfer to another \citep{wang2026timeseriesfoundationmodel}.

\subsection{Deployment validation and retry accounting}
\label{sec:agentic}

\begin{figure*}[t]
\centering
\includegraphics[width=\textwidth]{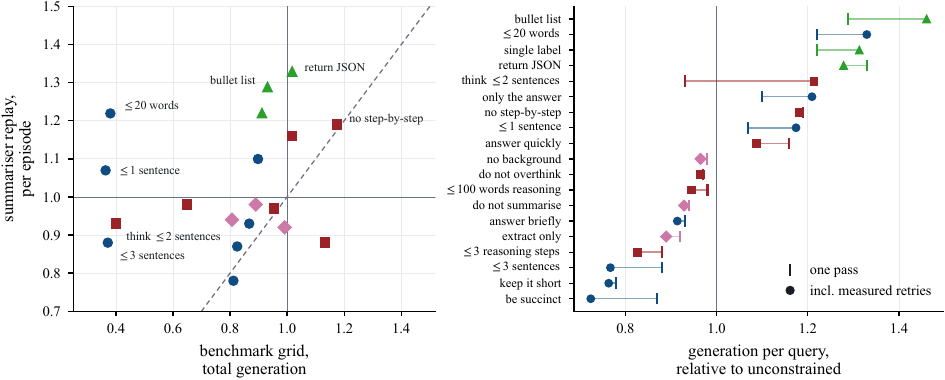}
\caption{Deployed summariser, \nAgenticQueries{} replayed episodes per condition. Left: per-episode generation against benchmark-grid total generation. Points above $y{=}1$ cost more than adding no constraint. Right: per-query generation in one pass (tick) and after charging measured retries (marker).}
\label{fig:agentic}
\end{figure*}

Repeating the measurement on the deployed summariser prompt with replayed fold inputs reveals that the benchmark ordering does not survive, as the left panel of Figure~\ref{fig:agentic} shows. \nLostTransfer{} constraints that reduce total generation on the benchmark raise it per episode here, among them \lostCons{}. \emph{At most 20 words} moves from \gTwentyW{} on the benchmark to \agTotTwentyW{} on the component, and \emph{at most three sentences} from \gThreeSent{} to \agTotThreeSent{}. In total, \nGenUp{} of \nConstraints{} constraints raise generation per query. The direction is intelligible. The deployed prompt is longer and more structured than a benchmark template, and the constraint least compatible with the component's job, a twenty-word cap on a summariser, is among the worst. Which constraints pay depends on the target component instead of being a fixed property of the instruction alone.

A cheaper call that fails is not cheaper. The replayed episodes run to success or exhaustion, so we can charge each constraint its actual retries instead of assuming a retry policy. In the unconstrained condition, \succBaseAg{} of episodes succeed at \attemptsBase{} attempts on average, and retries already account for a factor of \retryOverhead{} in unconstrained generation per query. Once retries are charged, \nEffUp{} of \nConstraints{} constraints end above break-even, compared to \nGenUp{} on the single-pass measure, as the right panel of Figure~\ref{fig:agentic} and Table~\ref{tab:agentic} in Appendix~\ref{app:percons} show. Eight of these already exceed break-even in a single pass, before any correctness score is involved. The most instructive reversal is \flipCons{}. It lowers single-pass generation to \agTotThinkTwo{} but drops success from \succBaseAg{} to \agSuccThinkTwo{}, and the extra attempts turn that into \effThinkTwo{}, with a 99\% interval of [1.08, 1.36]. This is also the constraint that the best fixed policy of \S\ref{sec:select} would choose, a caution about optimising a per-call objective without accounting for downstream failures.

The difference between measured and assumed retries can be substantial. The textbook adjustment $g\cdot p_0/p_c$, the single-pass ratio times the ratio of success rates, predicts \gapPred{} for \emph{\gapCons{}} where the episodes actually spent \gapMeas{}, because failures are not independent of how much the failing episode generated. Four of the five constraints that raise reasoning on the benchmark also cost more per query here once retries are charged, so the list of what to avoid carries over to this component. Answer caps that conflict with the summary reverse in the other direction, at \effTwentyW{} for \emph{at most 20 words} and \effOneSent{} for \emph{at most one sentence}, while \emph{at most three sentences} saves at \effThreeSent{}.

\subsection{Per-item selection}
\label{sec:select}

Because all \nConstraints{}$+1$ conditions were executed on every item, we can evaluate per-item selection exactly without off-policy estimation. Over \selCtx{} contexts, we score each choice by the objective $\text{correct} - \selLambda \cdot \text{generation}/\text{baseline generation}$, a cost-adjusted accuracy that the system does not optimise. The best single constraint applied everywhere is \emph{\selBestFixed{}}, and it is the best choice for only 15\% of items, and \selDisagree{} would prefer something else.

\begin{figure*}[t]
\centering
\includegraphics[width=\textwidth]{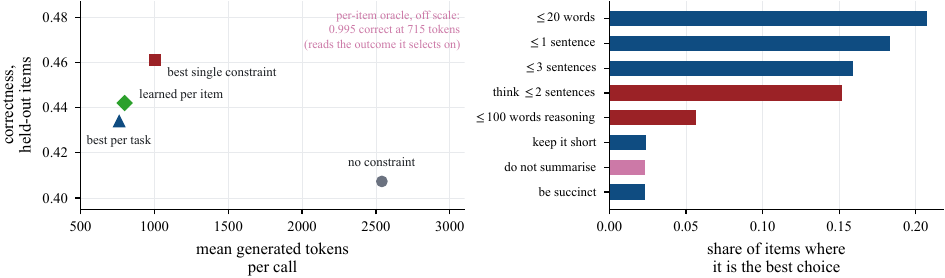}
\caption{Left: implementable selection policies on held-out items. The per-item oracle is off scale and annotated. Right: share of items for which each constraint is the best choice.}
\label{fig:select}
\end{figure*}

This heterogeneity is real but not exploitable from the information available before the call. A rule fit on pre-call context (prompt length, the item's unconstrained profile, task identity) and scored on held-out items reaches \selLearnR{} using \selLearnActs{} distinct constraints, against \selPerTaskR{} for simply choosing the best constraint per task and \selFixedR{} for the best fixed choice, as Table~\ref{tab:select} and Figure~\ref{fig:select} show. The learned rule matches per-task selection and does not beat it. The per-item oracle reaches \selOracleR{}, but it reads the correctness label it is selecting on and represents an unachievable information-theoretic bound.

The actionable finding is the gap between per-task and fixed selection. Choosing per task cuts generation from \selFixedG{} to \selPerTaskG{} tokens per call, \selGainG{} less, at a small cost in correctness. Adapting per task pays, while adapting per item is visible in the data but out of reach from the available context.

Fixed constraints also trade generation against correctness along a Pareto frontier of explicit bounds. It runs from \emph{$\leq$1 sentence} (\absOneSent{} tokens, \qOneSent{} correct) and \emph{$\leq$3 sentences} (\absThreeSent{}, \qThreeSent{}) to \emph{think $\leq$2 sentences} (\absThinkTwo{}, \qThinkTwo{}) and \emph{$\leq$100 words of reasoning} (\absThinkHundred{}, \qThinkHundred{}), while the unconstrained prompt (\baseGen{}, \baseQual{}) is dominated. Appendix~\ref{app:select} repeats this comparison for $\lambda$ from 0 to 2, where per-task selection matches or beats the best single constraint.

\begin{table}[t]
\centering\footnotesize
\setlength{\tabcolsep}{2.5pt}
\begin{tabular}{lrrr}
\toprule
policy & objective & gen tok & ok \% \\
\midrule
no constraint & -0.293 & 2{,}540 & 40.7 \\
best single constraint & +0.183 & 1{,}003 & 46.1 \\
best per task & +0.239 & 762 & 43.4 \\
learned per item & +0.239 & 799 & 44.2 \\
\midrule
per-item oracle & +0.805 & 715 & 99.5 \\
\bottomrule
\end{tabular}

\caption{Selection policies on held-out items ($n=\selLearnN{}$). Objective is $\text{correct}-\selLambda\cdot\text{gen}/\text{baseline gen}$ (higher is better). The oracle reads the outcome it selects on and is not implementable.}
\label{tab:select}
\end{table}

\subsection{Robustness and cross-family generality}
\label{sec:robust}

\paragraph{Outcome concordance.} Restricting to items where the constrained and unconstrained calls receive the same correctness score, the reductions hold. \emph{At most three sentences} moves from \bThreeSent{} to \concThreeSent{}, \emph{think for at most two sentences} from \bThinkTwo{} to \concThinkTwo{}, and the largest increase, \emph{no step-by-step reasoning}, from \bNoStepwise{} to \concNoStepwise{}. The measured channel movements are therefore not accounted for by changes in the recorded outcome.

\paragraph{Compliance.} Compliance is high for constraints that impose a checkable property on the answer, at \obLabel{} for a single label, \obJson{} for a schema, and \obTwentyW{} for a word cap, confirming that the reasoning-channel increases occur where the answer plainly obeyed the instruction. The qualitative computation instructions are the lowest (\obThinkTwo{} for \emph{think for at most two sentences}, \obNoOverthink{} for \emph{do not overthink it}), and for those the evidence establishes an answer--reasoning dissociation, while leaving open how the model construed the instruction.

\paragraph{Timing.} Job completion time follows total generation for every constraint, as expected from a token-bound decode and shown in column $r_{\text{time}}$ of Table~\ref{tab:percons} in Appendix~\ref{app:percons}. The answer channel alone does not track it, confirming that the token accounting carries through to wall-clock cost.

\paragraph{Cross-family generality.}
\label{sec:crossmodel}
The same grid applied to two further reasoning lineages reproduces the dissociation, as detailed in Appendix~\ref{app:xmodel}. Baseline behaviour differs substantially, at \baseQwenRsn{} reasoning tokens per call for the primary model against \baseLlamaRsn{} and \basePhiRsn{}, so the models are not being asked to compress comparable amounts. On R1-Distill-Llama-8B, \nLlamaRed{} constraints reduce the reasoning channel and \nLlamaUp{} raise it, with \nLlamaDissoc{} shortening the answer without reducing the trace. On Phi-4-mini-reasoning the counts are \nPhiRed{}, \nPhiUp{} and \nPhiDissoc{}. The non-reasoning checkpoint (Qwen3-4B-Instruct-2507) compresses its single output under the same instructions (\aInstThreeSent{} for \emph{at most three sentences}, \aInstNoStepwise{} for \emph{no step-by-step reasoning}), so the wording moves output length even without a second channel.

\section{Discussion}

The most immediate implication is that answer length is not a valid proxy for generation volume on reasoning models. Output length, compression ratio, and answer-token counts all describe a channel that accounts for only \baseAnsPct{} of what the unconstrained call generates here, and its movement does not track the rest, neither in magnitude nor, for \nRsnRaise{} of \nConstraints{} constraints, in sign. The largest answer reduction in our inventory, \emph{output a single label} at \aLabel{}, comes with a reasoning channel that grew. An efficiency claim evidenced by response length alone is under-determined, and can be exactly backwards.

A second implication concerns which instructions actually work. The effective constraints share an explicit bound in the units the model emits, sentences or words. The pattern holds on all three reasoning lineages, where the explicit bounds of Table~\ref{tab:xmodel} cut the reasoning channel and both step-based phrasings raise it. As \S\ref{sec:select} shows, choosing the constraint per task cuts generation by a further \selGainG{} over a fixed one. Qualitative brevity directives (\emph{be succinct}, \emph{keep it short}) achieve less, and naming a unit the model does not directly emit (\emph{steps}) can backfire. One possible explanation is that a countable bound gives the model a concrete stopping criterion it can track during generation, whereas a vague instruction like \emph{do not overthink} leaves it to interpret what \emph{enough} means, and that interpretation may itself consume additional reasoning tokens. This is consistent with prior work reporting that a prompt style's effectiveness depends on the length budget it operates under \citep{sun-etal-2025-empirical}, and extends it to a channel with no stated budget. Prompt-level directives act through instruction following, whereas native effort or budget settings are enforced by the serving stack and form a separate control. The schema case is worth noting. A JSON requirement is the standard way to make a call machine-readable, it is obeyed \obJson{} of the time, it cuts the visible answer to \aJson{}, and it leaves total generation at \gJson{}.

Finally, the non-transfer of effects to the deployed component and the retry reversals of \S\ref{sec:agentic} suggest a minimum standard for any prompt-level cost claim. Record the channels separately, because the visible one is a minority of what the call generates. Calibrate against repeated executions of the unchanged prompt, because a few percent of movement can be drift. Measure on the target component with its actual retry behaviour, because a cheaper call that causes failures is not cheaper in aggregate.

\section{Conclusion}

We have shown that prompt-level instructions can make a reasoning model answer more concisely without reducing, and in some cases while increasing, what it generates in total. Across \nConstraints{} constraints, \nAnsReduce{} shorten the returned answer but only \nRsnReduce{} reduce the reasoning channel, while \nRsnRaise{} increase it, and \nNoSave{} produce no detectable total-generation saving. The constraints that reliably compress both channels specify an explicit bound in sentences or words, while instructions that name the computation split evenly between helping and hurting. The dissociation recurs on two further model families, and on a deployed summariser \nEffUp{} constraints cost more per query once retries are charged. For practitioners, the visible answer is an unreliable signal of what a call actually cost.

\section*{Limitations}

Our tasks are recurring support calls inside agentic and long-context systems, covering retrieval QA, summarisation, classification, and code continuation. This setting contrasts with benchmarks where a long reasoning trace is required for the task to succeed, such as competition mathematics or long-horizon planning. Whether the dissociation holds in that regime is open, and it is the regime where the trade-off between generation volume and accuracy would be sharpest. The \nConstraints{} constraints are collected by hand across the instruction types that prior work studies, so every count describes this inventory. All tasks and constraints are also in English, and reasoning behaviour under directives in other languages may differ.

Finally, we measure token counts per channel without inspecting what the model did with them. These counts do not explain \emph{why} an instruction such as \emph{no step-by-step reasoning} leaves the trace at \bNoStepwise{} of its unconstrained length, whether the model spends the additional tokens deliberating about the constraint itself, restates in prose what it would otherwise have written as enumerated steps, or reaches the same answer by a longer route. Separating those explanations would require analysing the semantics of the traces instead of their volume, and the serialised trace is in any case an unreliable report of what determined the answer \citep{chen2025reasoningmodelsdontsay}. Our findings establish the accounting consequence and its stability across tasks, models, and a deployed component, while leaving its internal cause open.

\section*{Ethical Considerations}

This work measures serving-side generation volume on public benchmarks \citep{bai-etal-2024-longbench} and on logged inputs to a component of a published agentic system \citep{Wu2025ReSumUL}. It involves no human subjects, no annotation of personal data, and no new data collection. The logged summariser inputs are replayed as recorded, and we report only aggregates.

The constraints we measure aim to reduce inference cost. Our finding that several of them raise total generation is a result practitioners can act on directly. At the same time, the fixed inventory and single serving configuration mean that the specific ratios we report should be re-measured on any target deployment instead of being treated as prescriptive recommendations.

\section*{Acknowledgments}

We thank the anonymous reviewers and the area chairs for their careful reading and constructive feedback, which helped improve this paper. We also thank the developers of the open models, benchmarks, and serving tools used in this study.

\bibliography{refs}

\renewcommand{\dbltopfraction}{0.9}
\renewcommand{\dblfloatpagefraction}{0.97}
\setcounter{dbltopnumber}{4}
\renewcommand{\topfraction}{0.9}
\renewcommand{\bottomfraction}{0.8}
\renewcommand{\textfraction}{0.05}
\setcounter{totalnumber}{6}
\setlength{\dbltextfloatsep}{12pt plus 2pt minus 2pt}
\setlength{\dblfloatsep}{7pt plus 2pt minus 2pt}
\begin{table*}[t]
\centering\footnotesize
\setlength{\tabcolsep}{1.8pt}
\begin{tabular}{lp{6.4cm}rlrrrrr}
\toprule
constraint & phrasing appended to the prompt & $r_{\text{reason}}$ & 99\% CI & $r_{\text{ans}}$ & $r_{\text{gen}}$ & $r_{\text{time}}$ & obeyed & ok \\
\midrule
\multicolumn{9}{l}{\emph{expression length}} \\
\quad $\leq$3 sentences & \emph{Answer in at most three sentences.} & 0.36$\downarrow$ & [0.35,\,0.37] & 0.44 & 0.37 & 0.39 & 89 & 43 \\
\quad $\leq$1 sentence & \emph{Answer in at most one sentence.} & 0.40$\downarrow$ & [0.39,\,0.41] & 0.13 & 0.36 & 0.38 & 88 & 40 \\
\quad $\leq$20 words & \emph{Answer in at most 20 words.} & 0.42$\downarrow$ & [0.41,\,0.43] & 0.13 & 0.38 & 0.40 & 90 & 39 \\
\quad keep it short & \emph{Keep it short.} & 0.88$\downarrow$ & [0.87,\,0.89] & 0.38 & 0.81 & 0.82 & 85 & 39 \\
\quad be succinct & \emph{Be succinct.} & 0.90$\downarrow$ & [0.89,\,0.91] & 0.35 & 0.82 & 0.83 & 85 & 42 \\
\quad answer briefly & \emph{Answer briefly.} & 0.93$\downarrow$ & [0.92,\,0.94] & 0.47 & 0.87 & 0.87 & 86 & 48 \\
\quad only the answer & \emph{Give only the answer.} & 0.99\phantom{$\downarrow$} & [0.98,\,1.00] & 0.32 & 0.90 & 0.90 & 94 & 39 \\
\multicolumn{9}{l}{\emph{computation}} \\
\quad think $\leq$2 sentences & \emph{Think for at most two sentences before answering.} & 0.38$\downarrow$ & [0.37,\,0.39] & 0.53 & 0.40 & 0.42 & 62 & 47 \\
\quad $\leq$100 words reasoning & \emph{Use at most 100 words of reasoning before answering.} & 0.62$\downarrow$ & [0.61,\,0.63] & 0.83 & 0.65 & 0.66 & 58 & 49 \\
\quad do not overthink & \emph{Do not overthink it.} & 0.95$\downarrow$ & [0.94,\,0.96] & 0.98 & 0.95 & 0.95 & 70 & 42 \\
\quad answer quickly & \emph{Answer quickly.} & 1.06$\uparrow$ & [1.05,\,1.07] & 0.74 & 1.02 & 1.02 & 72 & 43 \\
\quad $\leq$3 reasoning steps & \emph{Reason in at most three steps before answering.} & 1.20$\uparrow$ & [1.19,\,1.21] & 0.71 & 1.13 & 1.13 & 66 & 48 \\
\quad no step-by-step & \emph{No step-by-step reasoning.} & 1.30$\uparrow$ & [1.28,\,1.32] & 0.38 & 1.17 & 1.17 & 83 & 31 \\
\multicolumn{9}{l}{\emph{surface form}} \\
\quad bullet list & \emph{Give your answer as a bullet list.} & 0.97\phantom{$\downarrow$} & [0.96,\,0.98] & 0.69 & 0.93 & 0.93 & 92 & 45 \\
\quad single label & \emph{Output a single label as your answer, nothing else.} & 1.05$\uparrow$ & [1.04,\,1.06] & 0.04 & 0.91 & 0.91 & 97 & 32 \\
\quad return JSON & \emph{Return your answer as JSON: \{"answer": "..."\}} & 1.14$\uparrow$ & [1.13,\,1.15] & 0.24 & 1.02 & 1.02 & 99 & 35 \\
\multicolumn{9}{l}{\emph{task scope}} \\
\quad do not summarise & \emph{Do not summarize.} & 0.86$\downarrow$ & [0.85,\,0.87] & 0.47 & 0.81 & 0.81 & 86 & 39 \\
\quad no background & \emph{Do not add background information.} & 0.96$\downarrow$ & [0.95,\,0.97] & 0.45 & 0.89 & 0.89 & 87 & 44 \\
\quad extract only & \emph{Extract only what the documents state.} & 1.03\phantom{$\downarrow$} & [1.02,\,1.04] & 0.75 & 0.99 & 0.99 & 91 & 49 \\
\midrule
(unconstrained) & --- & 1.00 & --- & 1.00 & 1.00 & 1.00 & 100 & 41 \\
\bottomrule
\end{tabular}

\caption{Every constraint, primary model. $\downarrow$ and $\uparrow$ mark the classification of \S\ref{sec:drift} on the reasoning channel. $r_{\text{time}}$ is the job-completion-time ratio, which follows total generation throughout. \emph{obeyed} is the rate at which the returned answer satisfies the constraint, and \emph{ok} is task correctness.}
\label{tab:percons}
\end{table*}

\begin{table*}[t]
\begin{minipage}[t]{0.49\textwidth}\vspace{0pt}
\centering\footnotesize
\setlength{\tabcolsep}{2.5pt}
\begin{tabular}{lrrrrrr}
\toprule
constraint & $r_{\text{reason}}$ & $r_{\text{ans}}$ & per & ok & tries & w/ \\
 & & & ep. & \% & & retries \\
\midrule
be succinct & 0.86 & 0.77 & 0.87 & 99.0 & 1.69 & 0.72 \\
keep it short & 0.80 & 0.90 & 0.78 & 97.3 & 1.93 & 0.76 \\
$\leq$3 sentences & 0.88 & 1.43 & 0.88 & 99.0 & 1.71 & 0.77 \\
$\leq$3 reasoning steps & 0.90 & 0.72 & 0.88 & 97.1 & 1.93 & 0.83 \\
extract only & 0.93 & 0.98 & 0.92 & 96.9 & 1.96 & 0.89 \\
answer briefly & 0.93 & 1.05 & 0.93 & 97.0 & 1.96 & 0.91 \\
do not summarise & 0.93 & 1.06 & 0.94 & 97.0 & 1.95 & 0.93 \\
$\leq$100 words reasoning & 1.02 & 1.14 & 0.98 & 96.7 & 1.94 & 0.95 \\
do not overthink & 0.99 & 1.12 & 0.97 & 96.7 & 1.98 & 0.96 \\
no background & 1.05 & 1.03 & 0.98 & 97.1 & 1.93 & 0.96 \\
answer quickly & 1.19 & 1.03 & 1.16 & 97.0 & 1.91 & \textbf{1.09} \\
$\leq$1 sentence & 1.05 & 0.79 & 1.07 & 94.2 & 2.18 & \textbf{1.17} \\
no step-by-step & 1.18 & 0.82 & 1.19 & 96.7 & 1.93 & \textbf{1.18} \\
only the answer & 1.19 & 1.32 & 1.10 & 93.3 & 2.24 & \textbf{1.21} \\
think $\leq$2 sentences & 0.96 & 0.97 & 0.93 & 87.9 & 2.57 & \textbf{1.21} \\
return JSON & 1.36 & 0.58 & 1.33 & 97.2 & 1.93 & \textbf{1.28} \\
single label & 1.23 & 0.71 & 1.22 & 94.3 & 2.19 & \textbf{1.31} \\
$\leq$20 words & 1.31 & 0.32 & 1.22 & 94.2 & 2.17 & \textbf{1.33} \\
bullet list & 1.37 & 1.94 & 1.29 & 93.8 & 2.24 & \textbf{1.46} \\
\midrule
(unconstrained) & 1.00 & 1.00 & 1.00 & 96.7 & 1.96 & 1.00 \\
\bottomrule
\end{tabular}

\caption{Deployed summariser. $r_{\text{reason}}$ and $r_{\text{ans}}$ are per-call ratios over matched folds, \emph{per episode} is generation per query, \emph{tries} is mean attempts, and \emph{with retries} charges each condition its own attempts. Bold marks a net loss.}
\label{tab:agentic}
\end{minipage}\hfill
\begin{minipage}[t]{0.475\textwidth}\vspace{0pt}
\centering\footnotesize
\setlength{\tabcolsep}{3.5pt}
\begin{tabular}{lrrrr}
\toprule
constraint & \multicolumn{2}{c}{$r_{\text{reason}}$} & \multicolumn{2}{c}{$\Delta$ correct} \\
\cmidrule(lr){2-3}\cmidrule(lr){4-5}
 & judge & metric & judge & metric \\
\midrule
$\leq$3 sentences & 0.41 & 0.25 & +0.022 & +0.023 \\
think $\leq$2 sentences & 0.45 & 0.22 & +0.058 & +0.050 \\
$\leq$1 sentence & 0.43 & 0.32 & -0.007 & -0.013 \\
$\leq$20 words & 0.40 & 0.47 & -0.014 & -0.021 \\
$\leq$100 words reasoning & 0.60 & 0.67 & +0.091 & +0.071 \\
do not summarise & 0.86 & 0.85 & -0.017 & -0.019 \\
keep it short & 0.88 & 0.88 & -0.015 & -0.023 \\
be succinct & 0.90 & 0.90 & +0.014 & +0.006 \\
answer briefly & 0.93 & 0.93 & +0.074 & +0.062 \\
do not overthink & 0.96 & 0.94 & +0.011 & +0.005 \\
no background & 0.96 & 0.96 & +0.031 & +0.025 \\
bullet list & 0.97 & 0.96 & +0.042 & +0.028 \\
only the answer & 0.99 & 0.99 & -0.019 & -0.028 \\
extract only & 1.03 & 1.02 & +0.084 & +0.059 \\
single label & 1.05 & 1.04 & -0.088 & -0.094 \\
answer quickly & 1.06 & 1.07 & +0.018 & +0.023 \\
return JSON & 1.14 & 1.13 & -0.060 & -0.062 \\
$\leq$3 reasoning steps & 1.23 & 1.12 & +0.075 & +0.074 \\
no step-by-step & 1.31 & 1.27 & -0.103 & -0.090 \\
\bottomrule
\end{tabular}

\caption{The two scoring families compared. \emph{judge} pools the \nJudgeTasks{} LLM-scored tasks, \emph{metric} the \nMetricTasks{} deterministically scored ones, and $\Delta$\,correct is the change from the unconstrained condition.}
\label{tab:metric}
\end{minipage}
\end{table*}

\appendix

\section{Full per-constraint results}
\label{app:percons}

\begin{figure*}[t]
\centering
\includegraphics[width=\textwidth]{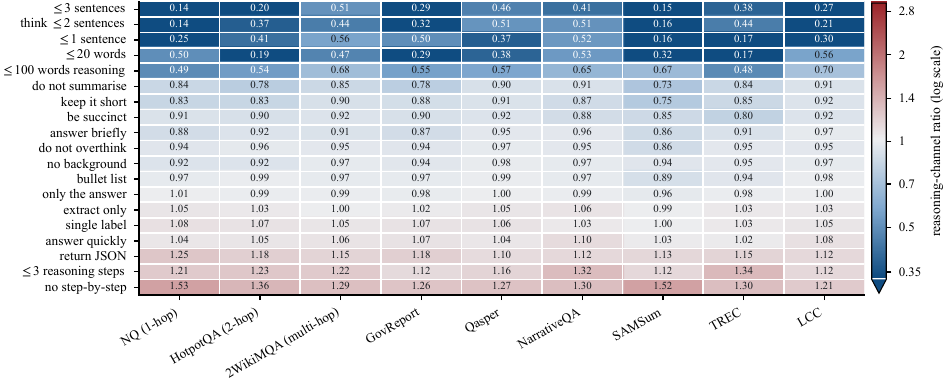}
\caption{Reasoning-channel ratio per task and constraint, log colour scale clipped at $0.35$--$2.8$ so the increase side stays legible. Cells carry their value. Rows ordered by the pooled ratio.}
\label{fig:bytask}
\end{figure*}

\begin{figure*}[t]
\centering
\includegraphics[width=\textwidth]{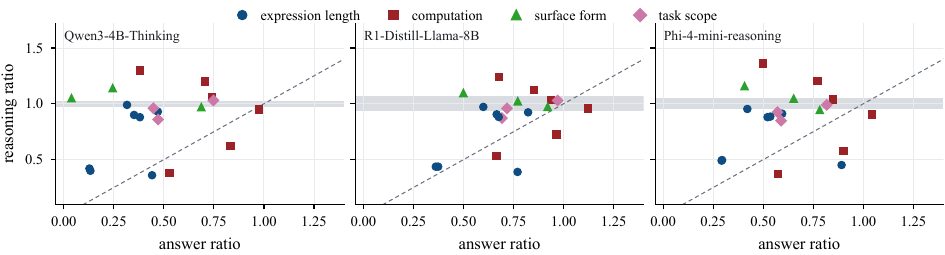}
\caption{Answer ratio against reasoning ratio for the three checkpoints with a reasoning channel, each against its own null band. Axes and encoding as in Figure~\ref{fig:plane}.}
\label{fig:models}
\end{figure*}

\begin{table*}[t]
\centering\footnotesize
\setlength{\tabcolsep}{1.3pt}
\begin{tabular}{l@{\hspace{7pt}}rrrr@{\hspace{7pt}}rrrr@{\hspace{7pt}}rrrr@{\hspace{7pt}}rrrr}
\toprule
 & \multicolumn{4}{c}{\emph{Qwen3-4B-Thinking}} & \multicolumn{4}{c}{\emph{R1-Distill-Llama-8B}} & \multicolumn{4}{c}{\emph{Phi-4-mini-reasoning}} & \multicolumn{4}{c}{\emph{Qwen3-4B-Instruct}} \\
unconstrained tokens \\
\quad reason & \multicolumn{4}{c}{2{,}193} & \multicolumn{4}{c}{768} & \multicolumn{4}{c}{1{,}043} & \multicolumn{4}{c}{no reasoning channel} \\
\quad answer & \multicolumn{4}{c}{347} & \multicolumn{4}{c}{121} & \multicolumn{4}{c}{345} & \multicolumn{4}{c}{208} \\
\cmidrule(lr){2-5} \cmidrule(lr){6-9} \cmidrule(lr){10-13} \cmidrule(lr){14-17}
constraint & $r_{\text{reason}}$ & $r_{\text{ans}}$ & $r_{\text{gen}}$ & obeyed & $r_{\text{reason}}$ & $r_{\text{ans}}$ & $r_{\text{gen}}$ & obeyed & $r_{\text{reason}}$ & $r_{\text{ans}}$ & $r_{\text{gen}}$ & obeyed & $r_{\text{reason}}$ & $r_{\text{ans}}$ & $r_{\text{gen}}$ & obeyed \\
\midrule
$\leq$3 sentences & 0.36$\downarrow$ & 0.44 & 0.37 & 89 & 0.39$\downarrow$ & 0.77 & 0.44 & 75 & 0.45$\downarrow$ & 0.89 & 0.56 & 42 & --- & 0.64 & 0.64 & 77 \\
$\leq$20 words & 0.42$\downarrow$ & 0.13 & 0.38 & 90 & 0.44$\downarrow$ & 0.37 & 0.43 & 65 & 0.50$\downarrow$ & 0.29 & 0.45 & 72 & --- & 0.25 & 0.25 & 78 \\
think $\leq$2 sentences & 0.38$\downarrow$ & 0.53 & 0.40 & 62 & 0.53$\downarrow$ & 0.67 & 0.55 & 46 & 0.37$\downarrow$ & 0.57 & 0.42 & 49 & --- & 0.59 & 0.59 & 52 \\
$\leq$100 words reasoning & 0.62$\downarrow$ & 0.83 & 0.65 & 58 & 0.72$\downarrow$ & 0.96 & 0.76 & 41 & 0.58$\downarrow$ & 0.90 & 0.66 & 47 & --- & 0.90 & 0.90 & 49 \\
no step-by-step & 1.30$\uparrow$ & 0.38 & 1.17 & 83 & 1.24$\uparrow$ & 0.68 & 1.16 & 59 & 1.36$\uparrow$ & 0.50 & 1.15 & 66 & --- & 0.49 & 0.49 & 71 \\
$\leq$3 reasoning steps & 1.20$\uparrow$ & 0.71 & 1.13 & 66 & 1.12$\uparrow$ & 0.85 & 1.09 & 48 & 1.21$\uparrow$ & 0.77 & 1.10 & 52 & --- & 0.80 & 0.80 & 57 \\
return JSON & 1.14$\uparrow$ & 0.24 & 1.02 & 99 & 1.10\phantom{$\downarrow$} & 0.50 & 1.01 & 83 & 1.16$\uparrow$ & 0.41 & 0.97 & 73 & --- & 0.39 & 0.39 & 85 \\
single label & 1.05$\uparrow$ & 0.04 & 0.91 & 97 & 1.02\phantom{$\downarrow$} & 0.77 & 0.99 & 4 & 1.05\phantom{$\downarrow$} & 0.65 & 0.95 & 18 & --- & 0.13 & 0.13 & 83 \\
\bottomrule
\end{tabular}

\caption{Cross-family measurement. Each block is that checkpoint's own complete grid at \nXItems{} items and \nXRuns{} executions, classified against its own null band, so the $\downarrow$ and $\uparrow$ marks are internally calibrated. The Qwen3-4B-Thinking block is the primary grid and repeats Table~\ref{tab:percons}.}
\label{tab:xmodel}
\end{table*}

Table~\ref{tab:percons} gives every constraint's phrasing verbatim, along with its effect on all four measured quantities on the primary grid, and Table~\ref{tab:agentic} the corresponding measurement on the deployed summariser, including the retries each condition's episodes incurred.

\paragraph{Retries.} In the replay a failed episode is retried up to five attempts, and each condition is charged the generation of every attempt it made.

\section{The correctness metric}
\label{app:metric}

Correctness enters the retry accounting of \S\ref{sec:agentic} and the objective of \S\ref{sec:select}, so a biased scorer would propagate into both. \nJudgeTasks{} of the \nTasks{} tasks are scored by an LLM judge, a practice whose agreement with human experts has been established for agentic and open-ended outputs \citep{luo2025agentauditor,luo2026ateliereval,luo2026workerville}, and \nMetricTasks{} by a deterministic metric with no model in the loop (token overlap on the two summarisation tasks, normalised edit similarity on code). Two checks bound the exposure.

First, a judge that rewarded length would inflate the scores of exactly the answers our constraints shorten. Within the unconstrained condition the three executions of an item differ only by sampling, so regressing correctness on answer length with item fixed effects isolates any such preference. The association is at most \verbMaxAbs{} in absolute value on any task, so no length preference is detectable.

Second, if judge behaviour drove the outcome changes, the two scoring families would disagree about them. They do not. As Table~\ref{tab:metric} shows, the change in correctness agrees in sign for \dqSignAgree{} of \nConstraints{} constraints, and the largest disagreement in magnitude is \dqMaxDiff{} (\emph{\dqMaxCons{}}). This does not establish that the judge is unbiased in general, since LLM judges are known to favour outputs resembling their own \citep{3737916.3740113}, but a model-level preference is common to every condition here, since all conditions are generated by the same model, and so cancels in the within-model differences we report. The length results of \S\ref{sec:baseline}--\S\ref{sec:main} do not involve the scorer at all.

\paragraph{Error types.} Each call logs correctness, compliance and whether the trace reached the cap, so Table~\ref{tab:err} splits wrong calls three ways. Under \emph{no step-by-step reasoning} the added error is capped calls, which rise from 6.9\% to 16.0\%, and violations of the instruction at 9.1\%. Under \emph{return JSON} it is capped calls at 11.3\%. Under \emph{output a single label} it is compliant wrong answers, which rise from 52.1\% to 56.4\%. All three declines occur on all nine tasks, with the largest on 2WikiMQA for \emph{no step-by-step reasoning} and on GovReport for the other two.

\begin{table}[H]
\centering\small
\setlength{\tabcolsep}{4pt}
\begin{tabular}{lrrrr}
\toprule
 & & \multicolumn{3}{c}{wrong, and} \\
\cmidrule(lr){3-5}
constraint & correct & capped & violates & complies \\
\midrule
unconstrained & 41.0 & 6.9 & --- & 52.1 \\
no step-by-step & 31.2 & 16.0 & 9.1 & 43.8 \\
single label & 32.0 & 9.8 & 1.8 & 56.4 \\
return JSON & 34.9 & 11.3 & 0.5 & 53.3 \\
\bottomrule
\end{tabular}

\caption{Outcome of each call under the three constraints with the largest correctness declines, in \% of calls.}
\label{tab:err}
\end{table}

\begin{table*}[t]
\begin{minipage}[t]{0.48\textwidth}\vspace{0pt}
\centering\footnotesize
\setlength{\tabcolsep}{2.5pt}
\begin{tabular}{lrrrr}
\toprule
 & $\leq$20 & think $\leq$2 & $\leq$3 & return \\
total generation & words & sentences & steps & JSON \\
\midrule
\multicolumn{5}{l}{\emph{Natural Questions}} \\
\quad DeepSeek-V4-Flash & 0.553$\downarrow$ & 0.642$\downarrow$ & 1.002\phantom{$\downarrow$} & 0.991\phantom{$\downarrow$} \\
\quad gpt-5-nano & 0.748$\downarrow$ & 1.037\phantom{$\downarrow$} & 1.408$\uparrow$ & 0.806$\downarrow$ \\
\multicolumn{5}{l}{\emph{GovReport}} \\
\quad DeepSeek-V4-Flash & 0.103$\downarrow$ & 0.809$\downarrow$ & 0.977\phantom{$\downarrow$} & 0.951\phantom{$\downarrow$} \\
\quad gpt-5-nano & 0.353$\downarrow$ & 1.058\phantom{$\downarrow$} & 1.019\phantom{$\downarrow$} & 1.124\phantom{$\downarrow$} \\
\bottomrule
\end{tabular}

\caption{Total generation on two metered reasoning APIs, as a ratio to the unconstrained prompt. $\downarrow$ and $\uparrow$ mark a 99\% interval entirely below or above that grid's own null band.}
\label{tab:api}
\end{minipage}\hfill
\begin{minipage}[t]{0.48\textwidth}\vspace{0pt}
\centering\footnotesize
\setlength{\tabcolsep}{2.5pt}
\begin{tabular}{rlrrrr}
\toprule
 & best single & & per & & learned, no \\
$\lambda$ & constraint & single & task & learned & correctness \\
\midrule
0.0 & $\leq$100 w.\ reas. & 0.494 & 0.496 & 0.565 & 0.491 \\
0.1 & $\leq$100 w.\ reas. & 0.428 & 0.435 & 0.492 & 0.432 \\
0.3 & think $\leq$2 & 0.342 & 0.357 & 0.380 & 0.353 \\
0.5 & think $\leq$2 & 0.262 & 0.296 & 0.306 & 0.295 \\
0.7 & think $\leq$2 & 0.183 & 0.239 & 0.239 & 0.238 \\
1.0 & $\leq$3 sent. & 0.076 & 0.155 & 0.156 & 0.155 \\
1.5 & $\leq$1 sent. & $-$0.101 & 0.015 & 0.017 & 0.017 \\
2.0 & $\leq$1 sent. & $-$0.268 & $-$0.123 & $-$0.119 & $-$0.118 \\
\bottomrule
\end{tabular}

\caption{Objective on held-out items as $\lambda$ varies. $\lambda=\selLambda$ is the setting of Table~\ref{tab:select}.}
\label{tab:sweep}
\end{minipage}
\end{table*}

\begin{table*}[t]
\centering\footnotesize
\setlength{\tabcolsep}{4pt}
\begin{tabular}{lllll}
\toprule
task & Qwen3-4B-Thinking & R1-Distill-Llama-8B & Phi-4-mini-reasoning & Qwen3-4B-Instruct \\
\midrule
NQ & think $\leq$2 (0.23, $+$0.053) & think $\leq$2 (0.41, $+$0.077) & think $\leq$2 (0.31, $+$0.035) & JSON (0.13, $+$0.048) \\
HotpotQA & $\leq$20 words (0.18, $-$0.012) & $\leq$3 sent. (0.33, $+$0.012) & think $\leq$2 (0.42, $+$0.018) & label (0.13, $+$0.073) \\
2WikiMQA & think $\leq$2 (0.44, $+$0.094) & $\leq$20 words (0.45, $-$0.063) & think $\leq$2 (0.43, $+$0.005) & JSON (0.14, $+$0.087) \\
GovReport & $\leq$20 words (0.19, $-$0.017) & $\leq$20 words (0.35, $-$0.020) & $\leq$20 words (0.34, $-$0.072) & label (0.12, $-$0.057) \\
Qasper & $\leq$1 sent. (0.37, $+$0.024) & $\leq$3 sent. (0.47, $-$0.007) & think $\leq$2 (0.47, $+$0.007) & label (0.34, $+$0.037) \\
NarrativeQA & $\leq$3 sent. (0.41, $+$0.027) & $\leq$3 sent. (0.42, $-$0.010) & think $\leq$2 (0.49, $+$0.028) & none \\
SAMSum & think $\leq$2 (0.18, $+$0.040) & $\leq$1 sent. (0.28, $+$0.010) & think $\leq$2 (0.26, $+$0.047) & label (0.21, $+$0.018) \\
TREC & $\leq$20 words (0.17, $-$0.027) & $\leq$1 sent. (0.23, $+$0.025) & $\leq$1 sent. (0.31, $+$0.005) & label (0.44, $+$0.008) \\
LCC & think $\leq$2 (0.25, $+$0.065) & $\leq$1 sent. (0.35, $+$0.020) & think $\leq$2 (0.28, $+$0.027) & label (0.15, $+$0.008) \\
\bottomrule
\end{tabular}

\caption{Best constraint per task and model at $\lambda=\selLambda{}$, with the generation ratio of that constraint and its change in correctness against the unconstrained prompt.}
\label{tab:best}
\end{table*}

\section{Per-task heterogeneity}
\label{app:bytask}

Figure~\ref{fig:bytask} resolves the pooled reasoning-channel ratio of Table~\ref{tab:percons} into its \nTasks{} tasks. Every constraint that clears the null band keeps its sign across tasks, while the magnitude is not stable, which is why \S\ref{sec:main} reads the pooled figure as an ordering instead of a transferable number.

\paragraph{Where the increase occurs.} Under \emph{no step-by-step reasoning} 77\% of items reason longer than they do unconstrained, with 67--83\% doing so on every task. The increase is largest where the unconstrained trace is short, with ratios of 1.50, 1.39, 1.34 and 1.21 across quartiles of unconstrained trace length. In the longest quartile the share of calls at the cap rises from 27.6\% to 46.9\%, so the increase there is larger than 1.21 shows.

\section{Cross-family measurement}
\label{app:xmodel}

Figure~\ref{fig:models} and Table~\ref{tab:xmodel} report the measurement across checkpoints. Each is classified against its own null band, estimated from its own repeated executions, so the marks are internally calibrated and no cross-model comparison of ratios is implied.

\section{Serving configuration}
\label{app:config}

All models are served through vLLM \citep{10.1145/3600006.3613165} with the reasoning parser enabled, so the trace and the answer are returned as separate fields directly by the server without post-hoc splitting. Decoding is temperature $0.6$, top-$p$ $0.95$, one sample per cell, with the reasoning channel capped at \thinkCap{} tokens, as \S\ref{sec:censor} describes. Items are drawn per task with a fixed seed and the order of conditions is counterbalanced per item. The \nRuns{} executions of the primary grid use byte-identical prompts, which is what makes the null band of \S\ref{sec:drift} a like-for-like comparison. Correctness on short-answer tasks is scored by an LLM judge given the reference answer and asked only whether it is conveyed. Long-reference summarisation uses token overlap and code completion uses normalised edit similarity. The judge is Qwen3-4B, served with vLLM 0.21.0. It shares a base with one of the systems under test, and its verdict is binarised at a threshold, which bears on the retry accounting of \S\ref{sec:agentic} in particular.

\section{Metered reasoning APIs}
\label{app:api}

We ran the protocol on two metered reasoning APIs, DeepSeek-V4-Flash and gpt-5-nano, each against its own null band as defined in \S\ref{sec:drift}. Both report the reasoning tokens of a call separately from its returned answer. The tasks are closed-book Natural Questions (150 items) and GovReport summarisation (40 items), with three executions per cell.

Table~\ref{tab:api} gives total generation under four constraints. Three patterns recur. The answer shortens while the total does not, as when \emph{output a single label} on DeepSeek-V4-Flash question answering leaves the answer at 0.11 and the total at 0.96. Reasoning rises, as when \emph{reason in at most three steps} takes the reasoning channel of gpt-5-nano to 1.39 and its total to 1.41 on question answering, and \emph{return JSON} takes the reasoning channel to 1.26 on summarisation. And the total falls with the answer intact, as under \emph{think for at most two sentences} on DeepSeek-V4-Flash.

\section{Selection details}
\label{app:select}

The learned rule of \S\ref{sec:select} fits one least-squares regression per condition. It predicts the objective from the prompt length, the task identity, and the item's unconstrained reasoning length, answer length, completion time and correctness. It is fit on half of the items and scored on the other half. Features enter as $\log(1+x)$ with a one-hot task code, and items are split by even and odd identifiers. The unconstrained features come from the three unconstrained executions of the item, so the rule costs three extra calls per item, and the correctness feature also requires the reference answer.

Table~\ref{tab:sweep} repeats the comparison of Table~\ref{tab:select} for $\lambda$ from 0 to 2. Per-task selection matches or beats the best single constraint at every $\lambda$, and from $\lambda=\selLambda$ upward the learned rule adds nothing to it. Below that the learned rule scores higher only through the item's unconstrained correctness. That feature is computed from the reference answer, which a deployed system does not have, and it costs three extra calls. Without it the learned rule stays within 0.005 of per-task selection at every $\lambda$.

Table~\ref{tab:best} lists the constraint that maximises the objective on each task for each checkpoint. On the three reasoning models the winner is always an explicit bound in sentences or words. Which bound wins depends on the model as well as the task, and any two reasoning models agree on three to five of the \nTasks{} tasks. On the non-reasoning model a surface restriction wins on eight tasks.

\end{document}